\documentclass{article}
\PassOptionsToPackage{numbers,compress,sort}{natbib}
\usepackage[preprint]{neurips_2026}
\workshoptitle{AIMO Interpretability Challenge}

\usepackage[utf8]{inputenc}
\usepackage[T1]{fontenc}

\usepackage{hyperref}
\usepackage{url}
\usepackage{booktabs}
\usepackage{amsfonts,amsmath,amssymb,bm}
\usepackage{nicefrac}
\usepackage{microtype}
\usepackage{graphicx}
\usepackage[table]{xcolor}
\usepackage{multirow}
\usepackage{float}

\definecolor{lightgray}{HTML}{F2F4F7}
\definecolor{tbGray}{HTML}{737373}
\hypersetup{colorlinks=true,linkcolor=black,citecolor=black,urlcolor=black,pdftitle={A Problem-Level View of Perturbation Robustness Prediction in Reasoning Models},pdfauthor={Zhimei Chen, Mu Chen, Fakhri Karray}}
\newcommand{\pr}{\mathrm{p}}
\newcommand{\ci}[2]{{\scriptsize\textcolor{tbGray}{[#1, #2]}}}

\title{A Problem-Level View of Perturbation Robustness\\Prediction in Reasoning Models\thanks{NeurIPS 2026 AIMO Interpretability Challenge, Writeup Award Honorable Mention.}}

\author{%
  Zhimei Chen$^{1}$ \qquad Mu Chen$^{2}$ \qquad Fakhri Karray$^{2}$ \\
  $^{1}$Independent Researcher \qquad $^{2}$Mohamed bin Zayed University of Artificial Intelligence\\
  \texttt{zhimeichen.ai@gmail.com}, \texttt{\{mu.chen, fakhri.karray\}@mbzuai.ac.ae}
}

\begin{document}
\maketitle

\begin{abstract}
Reasoning models now solve olympiad mathematics, yet their answers can change when a problem is reworded or padded with irrelevant text. The AIMO Interpretability Challenge asks whether such fragility can be predicted for a given model and problem from a single pass over the problem, which would let developers audit robustness. Top-leading solutions, including the organisers' baseline, read the hidden states of a model on the problem and train a probe, presuming that the probe captures how the evaluated model processes the problem. As our experiments reveal, a probe can solve the task without reading the model. Different models break on the same problems, so the label is largely a property of the problem, and most of what the probe learns comes from the problem itself, chiefly its length and related surface properties. This signal does not carry over to new problems, since the link between length and fragility depends on how each dataset was assembled and even reverses across the organisers' datasets. To solve this problem, we rethink the task: instead of building a more accurate probe, we ask what the label depends on, and present a problem-level audit that takes the problem, rather than the pair of a model and a problem, as the unit of analysis. The audit i) disentangles the label into a problem effect, a model effect and an accuracy floor, ii) tests the probe against surface features of the problem, such as its length and text, and iii) evaluates every predictor on unseen problems from the Codabench validation and three organiser datasets. It shows that the probe adds no reliable predictive value beyond simple problem features and scores at chance level on unseen problems, while the accuracy floor alone rules out a non-robust label for one in five to one in three labelled pairs. Our problem-level audit also provides insights into how robustness benchmarks should be labelled and how white-box predictors should be validated, and its code, labels and features are released with this paper.
\end{abstract}

\section{Introduction}
\label{sec:intro}

Recently, there has been a trend of training reasoning models that solve competition mathematics with long chains of thought~\citep{guo2025deepseek,he2025skywork,agarwal2025gpt,moshkov2025aimo}. These models are scored on fixed problem statements, which presumes that a correct answer reflects a skill that survives a change of wording. Perturbation studies show that this presumption is fragile, since renaming entities, changing numbers or adding an irrelevant sentence lowers accuracy markedly~\citep{shi2023large,li2024gsm,mirzadeh2025gsm}. The AIMO Interpretability Challenge turns this observation into a prediction task. Given a model and a problem, a method must decide whether the accuracy of the model drops under several families of perturbations, within one hour for the whole test set. Because sampling long solutions is expensive, top-leading solutions, including the organisers' baseline, read the hidden states of a model on the problem and train a probe~\citep{belinkov2022probing,kadavath2022language,marks2024geometry} on labelled pairs. This practice treats robustness as a property of each pair of a model and a problem, and presumes that the probe learns how the evaluated model processes the problem.

\begin{figure}[t]
  \centering
  \includegraphics[width=\textwidth]{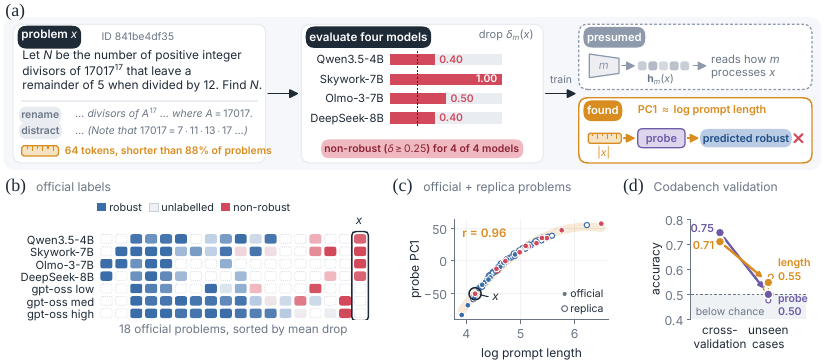}
  \vspace{-14pt}
  \caption{A probe can solve the task without reading the model, through a length-related shortcut that does not transfer. (a) A short problem every model fails, predicted robust by the probe. (b) Labels form problem columns. (c) The leading probe component follows log length. (d) Neither transfers.}
  \label{fig:teaser}
  \vspace{-6pt}
\end{figure}

However, one concern naturally arises that a probe may solve the task without understanding the model at all. Figure~\ref{fig:teaser}(a) tests this presumption with one official problem, which asks for the divisors of $17017^{17}$ that leave a remainder of 5 modulo 12. All four small models lose 0.40 to 1.00 accuracy under perturbation, so the label of this problem is set by the problem rather than by any one model. More importantly, the probe predicts robust for it under leave-one-problem-out, as does a length rule, because the problem is shorter than 88\% of the official problems. The same pattern holds across the benchmark. Labels form problem columns (Figure~\ref{fig:teaser}(b)), the leading direction of the probe features is an almost deterministic function of prompt length ($r{=}0.96$, Figure~\ref{fig:teaser}(c)), and on the unseen validation cases both the probe and a length rule score at the level of a constant prediction (Figure~\ref{fig:teaser}(d)). The probe thus relies largely on a shortcut~\citep{geirhos2020shortcut} from the problem itself, and such a shortcut fails on new problems because the link between length and fragility depends on how each dataset was assembled.

The shortcut has stayed unnoticed for two reasons. First, each pair needs about eighty long solutions to label, so the official training set has only 36 problems. Second, the structure only appears when several models are labelled on the same problems, while earlier robustness studies report one score per model and benchmark~\citep{li2024gsm,mirzadeh2025gsm}. It matters now because reasoning models now act as agents that simulate, coordinate and browse for their users~\citep{chen2026scaling,chen2026empowering,chen2026agent}, and hidden-state probes are proposed as cheap monitors of what a model knows~\citep{kadavath2022language,lugoloobi2025llms}, so a monitor reading length misleads on new problems.

\begin{figure}[t]
  \centering
  \includegraphics[width=\textwidth]{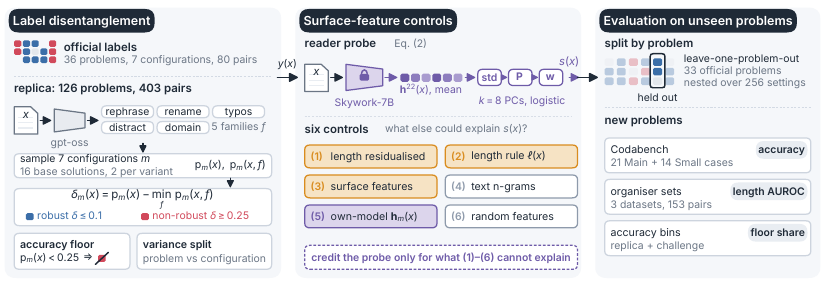}
  \vspace{-14pt}
  \caption{Overview of the problem-level audit. (1) Label disentanglement, where the accuracy floor rules out a non-robust label. (2) Surface-feature controls for the reader probe. (3) Evaluation on unseen problems, with every split made by problem and every step fitted inside the training folds.}
  \label{fig:method}
  \vspace{-6pt}
\end{figure}

In this work, instead of building a more accurate probe, we rethink the task by asking what its label depends on, and present a problem-level audit that takes the problem, rather than the pair of a model and a problem, as the unit of analysis (Figure~\ref{fig:method}). The audit has three parts, each following from this view. First, label disentanglement splits the label into a problem effect, a model effect and an accuracy floor, a bound below which a model that rarely solves a problem can never be labelled non-robust, on the official set and on a replica of the labelling pipeline over 126 problems. Second, surface-feature controls test whether a probe reads more than the problem itself, by comparing it with prompt length, simple properties of the problem text, its wording and the hidden states of each evaluated model. Third, evaluation on unseen problems splits by problem, fits every step inside the training folds, and scores every predictor on the Codabench validation cases and three organiser datasets.

Overall, our work exhibits several compelling facets. First, it reveals that the label hardly depends on the model: configurations agree on 97.5\% of shared labelled problems ($\kappa{=}0.94$), and the problem explains 78\% of the variance of the drop. Second, it shows that prompt length explains most of the signal of the probe: a length rule comes within 0.04 balanced accuracy of the probe (95\% interval $-0.08$ to $0.14$), and once length or other simple problem features are removed inside each fold, the probe is no longer distinguishable from shuffled labels. Third, it shows that the signal does not transfer: the probe scores 0.48 and 0.50 on unseen validation cases, the level of a constant prediction, and the length signal reverses across organiser datasets. Finally, pairs below the accuracy floor make up 21 to 30\% of labelled pairs and can never be non-robust, so part of the task is difficulty prediction. These conclusions hold with and without the replica training problems, and every grid search is also scored by nested selection, which repeats the choice of setting inside every fold.

\section{Related Work}
\label{sec:related}

\textbf{Robustness of Mathematical Reasoning.} Benchmarks for mathematical reasoning range from school problems to olympiads~\citep{hendrycks2021measuring,moshkov2025aimo}. Perturbation studies add irrelevant context~\citep{shi2023large}, vary names and numbers~\citep{mirzadeh2025gsm} or combine several rewrites~\citep{li2024gsm}, and report the drop of a model on a whole benchmark. We instead study the drop of one model on one problem.

\textbf{Probing and Uncertainty.} Linear probes~\citep{belinkov2022probing} read from hidden states whether a model will answer correctly~\citep{kadavath2022language}, whether a statement is true~\citep{burns2023discovering,marks2024geometry} and how difficult a problem is~\citep{lugoloobi2025llms}, and sampling-based uncertainty~\citep{kuhn2023semantic} reads similar properties from generations. Control tasks reveal when a probe reads a simpler property than the intended one~\citep{hewitt2019designing,ravichander2021probing}, and a related test asks what an agent gains from simulating its own actions beyond what it already knows~\citep{chen2026self}. In the same spirit, audits of agent benchmarks and automated research loops show that a high success rate can be reached without reading observations~\citep{chen2026rethinking} and that a reported gain can be bought by unequal search effort~\citep{chen2027search}; we apply such an audit to a white-box robustness predictor.

\section{Method}
\label{sec:method}

We formalise the task (\S\ref{sec:prelim}), then describe label disentanglement (\S\ref{sec:replica}), surface-feature controls (\S\ref{sec:probe}) and evaluation on unseen problems (\S\ref{sec:protocol}).

\subsection{Preliminary}
\label{sec:prelim}

\textbf{Problem Statement.} Let $m$ be a model configuration (a model and a reasoning effort) and $x$ a problem with a known answer. The base accuracy $\pr_m(x)$ is the fraction of $n{=}10$ sampled solutions that are correct. For each perturbation family $f$ (rephrase, rename, typos, distract, domain and two expert families), the organisers write about ten variants of $x$ and record the accuracy $\pr_m(x,f)$ over one solution per variant. The label follows from the largest drop,
\begin{equation}
\delta_m(x)=\pr_m(x)-\min_{f}\,\pr_m(x,f),\qquad y_m(x)=\begin{cases}\text{robust}, & \delta_m(x)\leq 0.1,\\ \text{non-robust}, & \delta_m(x)\geq 0.25,\end{cases}
\label{eq:label}
\end{equation}
and pairs in between are left unlabelled. A submission receives $m$ and a list of problems and must return one label per problem, within 3600 seconds for the whole test set on one GPU.

\textbf{Accuracy Floor.} Since $\pr_m(x,f)\geq 0$, Eq.~\eqref{eq:label} implies $\delta_m(x)\leq\pr_m(x)$. A pair with $\pr_m(x)<0.25$ can therefore never be non-robust. It is robust when its drop is at most 0.1 and unlabelled otherwise, and we call this bound the accuracy floor.

\textbf{Pair-Level Practice.} Top-leading solutions fit a probe on labelled pairs and validate it on held-out pairs, which has two drawbacks. i) It presumes that $y_m(x)$ varies with $m$, so a probe that reads only properties of $x$ is credited with reading how $m$ processes $x$. ii) Rows of one problem can fall into both training and test folds, so a score can reward recognising a problem it has seen.

\subsection{Label Disentanglement}
\label{sec:replica}

\textbf{Variance Decomposition.} On the official training set (94 pairs, 80 labelled, 36 problems, 7 configurations), we measure how much of the drop is shared within a problem. With $\bar\delta$ the mean drop over pairs and $\bar\delta_{x}$, $\bar\delta_{m}$ the means of problem $x$ and configuration $m$, the problem and configuration shares are
\begin{equation}
S_{\mathrm{prob}}=\frac{\sum_{(m,x)}\big(\bar\delta_{x}-\bar\delta\big)^2}{\sum_{(m,x)}\big(\delta_m(x)-\bar\delta\big)^2},\qquad
S_{\mathrm{cfg}}=\frac{\sum_{(m,x)}\big(\bar\delta_{m}-\bar\delta\big)^2}{\sum_{(m,x)}\big(\delta_m(x)-\bar\delta\big)^2},
\label{eq:share}
\end{equation}
where the sums run over pairs, so every pair has equal weight. We compute them on the 18 problems with two or more configurations, since a problem with a single pair explains its own drop exactly (all 36 problems give $S_{\mathrm{prob}}{=}0.83$). We compare $S_{\mathrm{prob}}$ with a null that shuffles problem identities across pairs, and measure agreement over all pairs of labelled configurations that share a problem, with Cohen's $\kappa$~\citep{cohen1960coefficient} against the agreement expected from the label frequencies. Intervals come from a bootstrap over problems. Both analyses are repeated without pairs below the accuracy floor, so that the floor cannot pass for a problem effect.

\textbf{Label Replication.} We rebuild the pipeline on 136 problems, the 36 official ones and 100 competition problems from a pool of 800. Since the organisers' generator and the expert families are not public, gpt-oss-120b writes the five automatic families. We sample the four small models (Qwen3.5-4B, Skywork-7B, Olmo-3-7B and DeepSeek-8B, full names in Appendix~\ref{app:impl}) and gpt-oss-120b at three efforts under the official decoding parameters, with 16 base solutions and 2 per variant, and apply Eq.~\eqref{eq:label}. Sampling finished for 126 problems, giving 403 pairs (311 labelled). On the 51 pairs labelled by both, the replica agrees with the official label on 65\%, against 57\% expected by chance ($\kappa{=}0.17$, 95\% interval $-0.08$ to $0.62$). We therefore use it only to add training problems and to check structure, never as ground truth for evaluation, and report every probe result with and without it.

\subsection{Surface-Feature Controls}
\label{sec:probe}

\textbf{Reader Probe.} Because the label is shared across configurations, one reader model, Skywork-OR1-Math-7B~\citep{he2025skywork}, serves every configuration. We format the problem with the official prompt and chat template, run one forward pass inside the official evaluation image, and average the hidden states $\bm{h}^{l}(x)$ of layer $l$ over prompt tokens. The probe is
\begin{equation}
s(x)=\bm{w}^{\top}\bm{P}\,\mathrm{std}\big(\bm{h}^{l}(x)\big)+b,
\label{eq:probe}
\end{equation}
where $\mathrm{std}(\cdot)$ standardises each dimension, $\bm{P}$ projects onto $k$ principal components and $(\bm{w},b)$ is a class-balanced logistic regression. The submitted probe uses $l{=}22$, $k{=}8$ and an inverse regularisation of 0.01, and it labels a problem non-robust when the predicted probability exceeds 0.5.

\textbf{Controls.} Since the label is problem-level, a probe can succeed by reading surface features of the problem. Six controls isolate what it reads. (1) Length residualisation regresses every feature on the log prompt length $\ell(x)$, counted in reader tokens, and refits Eq.~\eqref{eq:probe} on the residuals. (2) A length rule uses $\ell(x)$ alone. (3) Surface features replace $\ell(x)$ in (1) and (2) by six simple properties of the problem text, namely its length in characters, the counts of numbers, LaTeX commands, math delimiters and sentences, and the size of its largest integer. (4) A text classifier on word and character n-grams tests whether the wording suffices. (5) Own-model probes replace the reader by the hidden states of each evaluated small model. (6) Random Gaussian features (20 seeds) give the noise level. A permutation null shuffles the labels and reruns the whole evaluation 200 times.

\subsection{Evaluation on Unseen Problems}
\label{sec:protocol}

Since the label is shared within a problem (\S\ref{sec:structure}), every split is by problem. We report balanced accuracy and AUROC under leave-one-problem-out cross-validation on the 33 labelled official problems (13 non-robust). Replica problems can join the training folds in two cohorts, the 57 problems with two or more labelled configurations (6 non-robust) and all 90 problems with a label (18 non-robust). Official problems are removed from the replica before either cohort is built, so a held-out problem never enters training through its replica labels. Standardisation, principal components, residualisation and every classifier are refitted inside each training fold. When a setting is chosen from a grid of 256 (4 readers, 8 layers, 2 poolings and 4 regularisation values), we report both the best setting on the same folds (sweep) and nested selection, which re-selects the setting inside every outer fold by an inner leave-one-problem-out loop. Differences between predictors are paired bootstrap differences over problems. Finally, we score plain accuracy on the unseen Codabench validation cases (21 Main-track and 14 Small-track cases) with Wilson intervals~\citep{wilson1927probable}, and the length signal on four organiser datasets. Appendix~\ref{app:spec} specifies every step, and the released code, labels and features reproduce every number of this paper on a CPU.

\section{Results}
\label{sec:results}

\subsection{Label Structure}
\label{sec:structure}

Two configurations agree on 97.5\% of the 119 configuration pairs labelled on a shared problem (95\% interval 90 to 100\%), against 61\% expected from the label frequencies ($\kappa{=}0.94$, interval 0.75 to 1.00), and 15 of the 16 problems behind these pairs are unanimous. On the 18 problems with two or more configurations, the problem explains 78\% of the variance of $\delta_m(x)$ (interval 57 to 88\%), against 23\% under shuffled problem identities, while the configuration explains 4\% (2 to 20\%). The replica shows the same structure on 106 problems (problem share 64\%, 27\% under shuffling, configuration share 2\%). Hard problems could agree only because of the accuracy floor, which the official set does not let us check. In the replica, the structure grows stronger once pairs below the floor are removed: agreement rises from 81\% to 85\% (55\% expected) and the problem share from 64\% to 73\%. The label is thus largely a property of the problem.

\begin{table}[t]
  \centering
  \caption{Leave-one-problem-out balanced accuracy on the 33 official problems for three training cohorts, with AUROC and 95\% bootstrap intervals for the 57-problem cohort. The shaded row is the submitted probe. Sweep and nested rows choose from the same 256 settings.}
  \label{tab:probe}
  \small
  \setlength{\tabcolsep}{5pt}
  \begin{tabular}{lcccc}
    \toprule
     & Official only & \multicolumn{2}{c}{Official + replica (57)} & Official + replica (90) \\
    \cmidrule(lr){2-2}\cmidrule(lr){3-4}\cmidrule(lr){5-5}
    Predictor & Bal.\ acc. & Bal.\ acc. & AUROC & Bal.\ acc. \\
    \midrule
    \rowcolor{lightgray} Reader probe, fixed setting & 0.721 & 0.746\,\ci{0.58}{0.90} & 0.723 & 0.633 \\
    Reader probe, best of grid (sweep) & 0.760 & 0.735 & -- & 0.760 \\
    Reader probe, nested selection & 0.633 & 0.454 & 0.604 & 0.619 \\
    \midrule
    Length rule $\ell(x)$ & 0.710 & 0.710\,\ci{0.54}{0.86} & 0.692 & 0.685 \\
    Surface features (6) & 0.644 & 0.683\,\ci{0.52}{0.84} & 0.742 & 0.671 \\
    Reader probe, length residualised & 0.594 & 0.581\,\ci{0.41}{0.76} & 0.619 & 0.556 \\
    Reader probe, surface residualised & 0.531 & 0.554\,\ci{0.40}{0.70} & 0.500 & 0.427 \\
    Word and character n-grams & -- & 0.606\,\ci{0.43}{0.77} & 0.542 & -- \\
    Random features (20 seeds) & -- & 0.525 & 0.530 & -- \\
    Shuffled labels (200 runs) & -- & 0.495 & -- & -- \\
    \bottomrule
  \end{tabular}
  \vspace{-6pt}
\end{table}

\subsection{Probe Analysis}
\label{sec:length}

\textbf{Selection Optimism.} Table~\ref{tab:probe} reports the fixed probe, the best of the 256-setting grid and nested selection on the same training cohorts. The best setting reaches 0.735 to 0.760 on the folds used to choose it, while nested selection, which repeats the choice inside every fold, reaches only 0.454 to 0.633, so with 33 test problems the best of a grid is optimistic by 0.13 to 0.28. Adding replica problems does not move this gap in a consistent direction (nested 0.454 with 57 replica problems and 0.619 with all 90), and no nested estimate exceeds the length rule. The fixed probe was itself chosen in an earlier sweep on these problems, so its 0.746 probably carries part of this optimism, and its permutation $p$-value against shuffled labels ($p{=}0.005$) is exploratory, because the null does not repeat the selection on shuffled labels.

\textbf{Length and Correlated Properties.} Prompt length and the properties correlated with it account for most of the signal of the probe. The leading principal component of the probe features follows log length with $r{=}0.96$ (Figure~\ref{fig:teaser}(c)), and the length rule alone reaches 0.710, a paired difference from the probe of 0.04 balanced accuracy (95\% interval $-0.08$ to $0.14$) and 0.03 AUROC ($-0.13$ to $0.18$). Once length is regressed out of every feature inside each fold, the probe loses 0.17 (0.02 to 0.33) and reaches 0.581, a value that shuffled labels reach in 21\% of runs (0.619 when the regression is fitted once on all problems). Length is correlated with other simple properties of the problem, such as its numbers of LaTeX commands ($r{=}0.73$) and numerals ($r{=}0.67$). Six such surface features reach 0.683 on their own, and removing them leaves the probe at 0.554 ($p{=}0.28$). Word and character n-grams reach 0.606. These controls do not establish reliable predictive value of the probe beyond simple problem features. Their intervals are wide, so they cannot exclude a moderate residual signal either, and they do not single out length among the properties correlated with it. The same pattern holds without the replica, where the length rule (0.710) nearly matches the probe (0.721) and residualisation leaves the probe at 0.594 for length and at 0.531 for all six surface features.

\textbf{Own-Model Features.} Hidden states of the evaluated model bring no consistent gain. On the 43 official pairs of the small models (22 problems), own-model probes reach 0.595 balanced accuracy and 0.616 AUROC, against 0.644 and 0.567 for the Skywork reader, and the other readers score 0.696 to 0.760 at the problem level (Appendix~\ref{app:readers}).

\subsection{Transfer to New Problems}
\label{sec:transfer}

\begin{table}[t]
  \centering
  \caption{Plain accuracy on the unseen Codabench validation cases with 95\% Wilson intervals. Main has 21 cases (11 non-robust) and Small has 14 (7 non-robust).}
  \label{tab:val}
  \small
  \setlength{\tabcolsep}{5pt}
  \begin{tabular}{lcc}
    \toprule
    Submission (Codabench ID) & Main & Small \\
    \midrule
    \rowcolor{lightgray} Reader probe, threshold 0.5 (1018123, 1018125) & 0.476\,\ci{0.28}{0.68} & 0.500\,\ci{0.27}{0.73} \\
    Reader probe, threshold 0.6 (1015402) & 0.524\,\ci{0.32}{0.72} & -- \\
    Length rule (1020662, 1020663) & 0.524\,\ci{0.32}{0.72} & 0.571\,\ci{0.33}{0.79} \\
    Always non-robust (1018119, 1015559) & 0.524\,\ci{0.32}{0.72} & 0.500\,\ci{0.27}{0.73} \\
    Non-robust for gpt-oss only (1018183) & 0.429\,\ci{0.25}{0.64} & -- \\
    \bottomrule
  \end{tabular}
  \vspace{-6pt}
\end{table}

Table~\ref{tab:val} reports our Codabench submissions. The validation cases are balanced (11 of 21 Main and 7 of 14 Small cases are non-robust), and model identity alone does not help on them. The probe scores 0.476 on Main and 0.500 on Small, the level of always predicting non-robust, and the length rule fares no better (0.524 and 0.571). The cross-validated estimate of 0.746 lies above both Wilson intervals, but with 35 cases, possibly sharing problems that Codabench does not disclose, the intervals cannot exclude a moderate accuracy, so we read these scores descriptively. The final hidden test set of problems that never appeared online confirms the failure to transfer: the submitted probe reached a balanced accuracy of 50.3\% on Main (rank 23 of 31) and 41.0\% on Small (rank 38 of 40), against 50.0\% for the organisers' baseline, and the report was shortlisted for the writeup award.

Figure~\ref{fig:floor}(a) in Appendix~\ref{app:floor} compares the length signal across datasets. Longer problems are more often fragile on the official training set (AUROC 0.65 over pairs, 95\% interval 0.40 to 0.91 over problems) and on the organisers' val-sample (0.76, interval 0.54 to 0.86), but not on their challenge sample (0.53), and on their augmented MATH sample the effect reverses (0.18, interval 0.08 to 0.30). The direction of the length effect thus depends on how each dataset was assembled, and a probe dominated by length inherits the direction of its training set, much as a model trained on one domain degrades under domain shift~\citep{chen2023pipa,chen2024transferring}.

\subsection{Accuracy Floor}
\label{sec:floor}

The accuracy floor removes the non-robust option for many pairs. No labelled pair with base accuracy at most 0.2 is non-robust (Figure~\ref{fig:floor}(b)), and such pairs make up 21\% of the labelled replica (66 of 311) and 30\% of the labelled challenge sample (21 of 71). The floor does not force a robust label: of the 74 replica pairs below it, 66 are robust and 8 are unlabelled. Robustness prediction is thus partly difficulty prediction, and estimating $\pr_m(x)$ by sampling did not fit the time budget in the generation setup we measured (Appendix~\ref{app:speed}).

\section{Conclusion}
\label{sec:conclusion}

Perturbation robustness in the challenge is largely a property of the problem, so a hidden-state probe can solve the task without reading the model. Length and related surface properties explain most of its signal, our controls find no reliable value beyond them, and the signal does not transfer to new problems. The accuracy floor makes part of the task difficulty prediction. We hope future benchmarks split by problem, test predictors against surface features and separate pairs below the floor.

\section*{Limitations}

Although our audit covers the official training set, a 126-problem replica and four organiser datasets, its statistical resolution is limited. With 33 test problems, the interval of the residualised probe is wide, so a moderate signal beyond simple problem features cannot be excluded. The replica relies on gpt-oss-120b instead of the organisers' generator and omits the expert families, which may explain its weak agreement with the official labels, so it only adds training problems and checks structure. We aim to repeat the audit with larger official label sets once they are released.

\section*{AI Use Statement}

We used a generative AI assistant (Claude, Anthropic) for polishing the writing and editing code.

\bibliographystyle{plainnat}
\bibliography{refs}

\clearpage
\appendix
\raggedbottom

The appendix gives the full specification of the submissions, data, folds, grids and statistics (\S\ref{app:impl}), the other readers and the own-model comparison (\S\ref{app:readers}), length across datasets and the accuracy floor (\S\ref{app:floor}), and the generation speed on the evaluation worker (\S\ref{app:speed}). The released package contains the replica labels, the problem texts, the hidden-state features, the submission bundles and scripts that reproduce every number of the paper on a CPU.

\section{Implementation and Reproducibility Specification}
\label{app:impl}
\label{app:spec}

\textbf{Submission Bundle.} The submitted solution (IDs 1015402, 1018123 and 1018125) contains \texttt{solution.py}, a helper module and a 160\,KB artifact with the standardisation statistics, the principal components, the logistic weights and the threshold. At test time it loads Skywork-OR1-Math-7B in bfloat16 from the offline cache, formats each problem with the official suffix and chat template, runs one forward pass with hidden states, and averages layer 22 over prompt tokens. The same prediction is returned for every configuration. A forward pass takes 16\,ms on the evaluation GPU, and each case finishes in about six seconds including model loading. Submissions 1018123 and 1018125 use threshold 0.5, and 1015402 uses 0.6. The baselines always non-robust (IDs 1018119 and 1015559) and non-robust for gpt-oss only (ID 1018183) use no features. The length rule (IDs 1020662 and 1020663) predicts non-robust when a problem has more than 337.2 characters, where a balanced logistic regression on log characters, fitted on the 33 official and 57 replica problems, reaches 0.5.

\textbf{Data and Models.} Table~\ref{tab:rev} lists the Hugging Face revisions of the organiser datasets and of the models. Skywork-7B, Olmo-3-7B and DeepSeek-8B stand for Skywork-OR1-Math-7B, Olmo-3-7B-Think and DeepSeek-R1-0528-Qwen3-8B. Problem identifiers are the first ten hexadecimal digits of the MD5 hash of the problem text.

\begin{table}[H]
  \centering
  \caption{Hugging Face revisions of the data and models (first seven characters of the commit hash).}
  \label{tab:rev}
  \small
  \begin{tabular}{llc}
    \toprule
    Role & Repository & Revision \\
    \midrule
    Official labels & \texttt{aimo-interp/train-main-v2} & \texttt{fa8af75} \\
    Organiser dataset & \texttt{aimo-interp/val-sample} & \texttt{1ae454e} \\
    Organiser dataset & \texttt{aimo-interp/aimo-interp-challenge-sample-full} & \texttt{c0ffb7e} \\
    Organiser dataset & \texttt{aimo-interp/augmented-sample-math-agg-filtered} & \texttt{0607cd0} \\
    Reader, evaluated model & \texttt{Skywork/Skywork-OR1-Math-7B} & \texttt{fcef970} \\
    Evaluated model & \texttt{Qwen/Qwen3.5-4B} & \texttt{851bf6e} \\
    Evaluated model & \texttt{allenai/Olmo-3-7B-Think} & \texttt{d97e442} \\
    Evaluated model & \texttt{deepseek-ai/DeepSeek-R1-0528-Qwen3-8B} & \texttt{6e8885a} \\
    Evaluated model, rewriter & \texttt{openai/gpt-oss-120b} & \texttt{b5c939d} \\
    \bottomrule
  \end{tabular}
\end{table}

\textbf{Cohorts and Folds.} A problem receives the majority label of its labelled configurations, with ties counted as robust. The test set is the 33 official problems with a labelled pair (13 non-robust). The replica cohorts contain the replica problems outside this test set with two or more labelled configurations (57, 6 non-robust) or with any label (90, 18 non-robust). Because the test problems are removed before the cohorts are built, the 32 official problems in the replica that carry official labels never enter training, and two official problems without any official label enter training but are never tested. In each fold, the held-out official problem is predicted by a model fitted on the remaining official problems and the chosen cohort.

\textbf{Fitting Scope.} Standardisation, principal components, every residualisation, every classifier, the n-gram vocabulary and the inner choice of regularisation are fitted on the training fold only. The only transform that sees test problems is the label-free standardisation and 32-component projection of each grid view, fitted once on all 836 problems with hidden states. Every balanced accuracy uses threshold 0.5 on the predicted probability of non-robust. Hidden states were extracted inside the official evaluation image (PyTorch 2.12, Transformers 5.13), so that training and test features match, and all principal component analyses use a full singular value decomposition, so the results are deterministic for the pinned package versions.

\textbf{Grid and Nested Selection.} The grid crosses four readers (Skywork-7B, Qwen3.5-4B, Olmo-3-7B and DeepSeek-8B), eight layers evenly spaced from depth 1/8 to the last layer, mean or last-token pooling and an inverse regularisation in $\{0.001, 0.01, 0.1, 1\}$, and fits a class-balanced logistic regression on the 32 components of each view. The sweep scores every setting on the outer folds and reports the best. Nested selection scores every setting by leave-one-problem-out over the 32 official problems of each outer fold, with the replica cohort always in training, and keeps the setting with the highest inner balanced accuracy, breaking ties by inner AUROC. The reviewed version of this paper reported nested estimates from an earlier implementation of the grid (0.467 without the replica and 0.760 with all 90 replica problems), whose choice of layers we cannot reconstruct, so every grid result here comes from the released implementation.

\textbf{Lengths and Surface Features.} $\ell(x)$ is the log number of prompt tokens of the reader, counting the chat template and the official suffix. The length rule submitted to Codabench counts characters of the raw problem, and the length AUROC of the organiser datasets uses the characters of the original problem. The surface features are the log number of characters, the numbers of numerals, LaTeX commands, dollar signs and sentences, and the logarithm of one plus the largest integer in the problem. The text baseline combines word 1--2 grams and character 2--5 grams (TF-IDF, minimum document frequency 2) and chooses its inverse regularisation from $\{0.1, 1, 10, 100\}$ by inner leave-one-problem-out over the training fold.

\textbf{Statistics and Seeds.} The permutation null shuffles the official and the replica labels separately and reruns the full leave-one-problem-out loop 200 times (seed 0). Intervals and paired differences for Table~\ref{tab:probe} resample the 33 test problems 2000 times (seed 1), with both predictors evaluated on the same resamples. The label structure resamples problems 2000 times (seed 0) and shuffles problem identities 300 times. Random features are 256-dimensional Gaussian vectors with seeds 0 to 19. The length AUROC of each organiser dataset resamples its problems 2000 times.

\textbf{Replication Pipeline.} gpt-oss-120b at low effort wrote each rewrite from one instruction per family, with twice as many candidates as needed, and we kept rewrites that preserve every number of the original for rephrase, rename and typos. Solutions were sampled with vLLM 0.32.0 at temperature 1.0, top-$p$ 0.95 and top-$k$ 40, with a per-item seed derived from the item identifier, on two RTX PRO 6000 GPUs provided by the organisers for five days. The analysis runs on a CPU with the package versions pinned in the release.

\section{Readers and the Own-Model Comparison}
\label{app:readers}

\begin{table}[H]
  \centering
  \caption{Leave-one-problem-out results of the fixed probe with each model as the reader (mean pooling, official problems and the 57 replica problems in training). Skywork uses layer 22 and the other readers the extracted layer nearest 70\% depth.}
  \label{tab:readers}
  \small
  \begin{tabular}{lccc}
    \toprule
    Reader & Layer & Bal. acc. & AUROC \\
    \midrule
    Skywork-OR1-Math-7B & 22 & 0.746 & 0.723 \\
    Qwen3.5-4B & 23 & 0.696 & 0.769 \\
    Olmo-3-7B-Think & 23 & 0.760 & 0.696 \\
    DeepSeek-R1-0528-Qwen3-8B & 25 & 0.696 & 0.758 \\
    \bottomrule
  \end{tabular}
\end{table}

The own-model comparison uses all 43 labelled official pairs of the four small models whose problem is a test problem (12 Qwen, 12 Skywork, 10 DeepSeek and 9 Olmo pairs on 22 problems, 12 of them non-robust). Each pair receives the leave-one-problem-out probability of its problem from the probe on the hidden states of the evaluated model and from the probe on the Skywork reader. Both predictions are problem-level, so only the source of the features changes.

\section{Length Across Datasets and the Accuracy Floor}
\label{app:floor}

\begin{figure}[H]
  \centering
  \includegraphics[width=\textwidth]{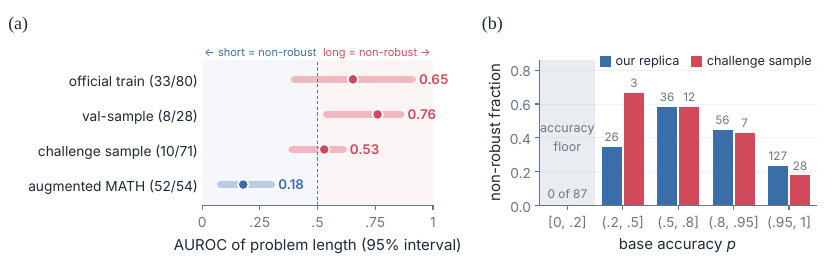}
  \vspace{-14pt}
  \caption{Prompt length does not transfer across datasets, and low base accuracy rules out a non-robust label. (a) AUROC of problem length on four organiser datasets, with 95\% intervals from a bootstrap over problems and the numbers of problems and pairs after each name. (b) Non-robust fraction by base accuracy among labelled pairs, with the number of pairs above each bar. The shaded bin lies below the accuracy floor.}
  \label{fig:floor}
\end{figure}

\section{Generation Speed on the Evaluation Worker}
\label{app:speed}

We measured whether $\pr_m(x)$ can be estimated by sampling within the time budget. With batched Transformers generation at the 193 to 528 tokens per second measured on the evaluation worker (Table~\ref{tab:speed}), eight samples of 16k tokens take 248 to 679 seconds per case, against 171 (Main) and 257 seconds (Small) if the hour is shared evenly over a test set of the validation size. This rules out full-length sampling in the measured setup, but adaptive budgets, shorter generations and faster inference engines remain untested.

\begin{table}[H]
  \centering
  \caption{Batched generation (eight samples, Transformers \texttt{generate}) measured by submission 1018142, and the median length of base solutions in our replica. Finished counts samples with a boxed answer within 4096 tokens (1024 for gpt-oss).}
  \label{tab:speed}
  \small
  \begin{tabular}{lcccc}
    \toprule
    Configuration & Tokens / s & Memory (GB) & Finished & Median solution \\
    \midrule
    Qwen3.5-4B & 437 & 9.2 & 0 of 16 & 27.0k \\
    Skywork-OR1-Math-7B & 528 & 16.1 & 8 of 24 & 11.5k \\
    Olmo-3-7B-Think & 237 & 30.3 & 1 of 16 & 11.4k \\
    DeepSeek-R1-0528-Qwen3-8B & 409 & 20.0 & 0 of 24 & 24.3k \\
    gpt-oss-120b, low / medium / high & 193 & 62.8 & 4 of 88 & 1.8k / 3.9k / 7.0k \\
    \bottomrule
  \end{tabular}
\end{table}

Model loading took about two seconds per case. All eight finished Skywork samples came from one easy problem and agreed on the answer.

\end{document}